\documentclass[sigconf]{acmart}

\copyrightyear{2027}
\acmYear{2027}

\setcopyright{cc}
\setcctype{by}

\acmConference[WSDM '27]
{Proceedings of the Twentieth ACM International Conference on Web Search and Data Mining}
{February 15--19, 2027}
{Hong Kong, China}

\acmBooktitle{Proceedings of the Twentieth ACM International Conference on Web Search and Data Mining (WSDM '27), February 15--19, 2027, Hong Kong, China}

\acmDOI{10.1145/3862322.3863758}
\acmISBN{979-8-4007-3117-4/2027/02}

\usepackage{latexsym}
\usepackage{makecell}
\usepackage{multirow}
\usepackage{soul}

\usepackage[inkscapeformat=png]{svg}
\usepackage{tcolorbox}
\usepackage{subcaption}

\usepackage{amsmath}

\usepackage{amssymb}

\usepackage{arydshln}
\usepackage{array}
\usepackage{colortbl}

\usepackage{pdflscape}

\usepackage{balance}

\definecolor{ForestGreen}{RGB}{34,139,34}

\title[Counter with Peace!]{
\textit{Counter with peace!} Persona-guided Discrete Stochastic Processes for Conditioned Counterspeech Generation}

\author{Aswini Kumar}
\authornote{Both authors contributed equally to this research.}
\affiliation{%
  \institution{Indian Institute of Technology Delhi}
  \city{New Delhi}
  \country{India}
}
\email{aswinikumarpadhi1995@gmail.com}

\author{Apoorv Jain}
\authornotemark[2]
\affiliation{%
  \institution{Indian Institute of Technology Delhi}
  \city{New Delhi}
  \country{India}
}
\email{apoorvjain.2122@gmail.com}

\author{Tanmoy Chakraborty}
\affiliation{%
  \institution{Indian Institute of Technology Delhi}
  \city{New Delhi}
  \country{India}
}
\email{tanchak@iitd.ac.in}

\begin{document}

\begin{abstract}

Imagine a hateful post spreading on social media -- and, in response, a renowned advocate of peace such as Mahatma Gandhi or Nelson Mandela stepping in to challenge it. What would such a response look like, and could their distinctive philosophies offer more persuasive ways to counter online hate? Existing counterspeech generation approaches largely rely on generic responses or condition generation on coarse socio-pragmatic (e.g., informative or denouncing) and affective attributes (e.g., sadness or disgust), with comparatively limited attention to the rhetorical strategies associated with influential philosophical personas. To bridge this gap, we introduce \texttt{PeaceCONAN}, a curated corpus of $9,792$ counterspeech instances grounded in the pacifist personas and philosophies of Mahatma Gandhi and Nelson Mandela. We further present \texttt{PULSE}, a novel discrete diffusion framework for persona-grounded counterspeech generation through latent style learning and adaptive fusion. \texttt{PULSE} integrates learned persona-specific representations with contextual features through adaptive fusion using a Continuous-Time Markov Chain formulation. Our two-phase pipeline first learns discrete persona-specific stylistic representations through vector quantization and subsequently injects these latent codes into the reverse diffusion process, dynamically modulating token-level transition rates during generation. Extensive experiments demonstrate that \texttt{PULSE} substantially outperforms 36 baselines, achieving $\sim 3$-point gains in ROUGE-$1$ and BERTScore, together with $\sim 2$-point improvements in ROUGE-$2$ and cosine similarity. Human evaluations indicate strong perceived persona fidelity, fluency, and argumentative effectiveness. Our findings suggest that integrating persona-specific rhetorical representations with contextual generation offers a promising direction for producing persona-consistent, contextually relevant, and rhetorically compelling responses to online hate. \footnote{%
\textit{\color{red} Warning: This paper contains content that some readers may find objectionable.}} The source code for \texttt{PULSE} is available on
\href{https://github.com/AswiniNLP/PULSE-Code}{GitHub}, and the \texttt{PeaceCONAN} dataset is available on \href{https://huggingface.co/datasets/Aswini123/PeaceCONAN}{Hugging Face}.  

\end{abstract}



\maketitle
\section{Introduction}


The growth of digital communication has expanded public engagement while amplifying hate speech (HS), threatening individual well-being and online discourse \cite{chung-et-al-2023-understanding-counterspeech, bonaldi-etal-2024-nlp}. HS spreads harmful stereotypes through offensive remarks \citep{10.1007/978-3-030-75762-5_55, parker-et-al-2023, benesch2016aconsiderations}, whereas counterspeech (CS) counters hostility through respectful exchange and constructive dialogue \cite{benesch2016aconsiderations, wright2017vectors}. As an alternative to censorship, CS protects freedom of expression while limiting hateful narratives \cite{schieb2016governing, chandrasekharan2017you}. However, the growing volume of derogatory content makes exclusively human-driven responses impractical \cite{leetaru-2019, fanton2021human}, necessitating scalable automated solutions. Consequently, machine learning approaches increasingly support CS detection and generation \cite{parker-et-al-2023, chung-et-al-2023-understanding-counterspeech}, driving the development of diverse benchmarks, datasets, and frameworks \cite{mathew2019thou, qian2019benchmark, fanton2021human, bonaldi-etal-2022-human}.

\begin{figure*}[t]
    \centering
    \includegraphics[width=0.85\textwidth]{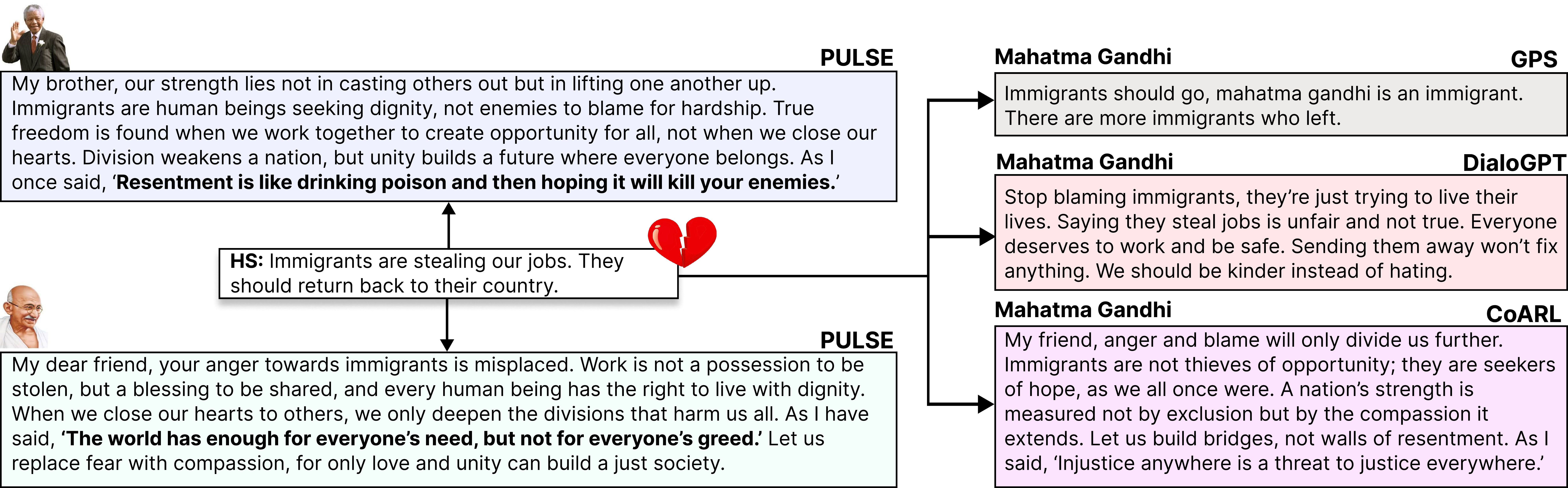}
\caption{A qualitative comparison of CS generated by GPS, DialoGPT, CoARL, and \texttt{PULSE}, illustrating differences in response coherence, contextual relevance, and persona-specific rhetorical expression. }

\label{figure1}

\end{figure*} 

{\bf Motivation.} Effective CS requires sophisticated engagement beyond mere politeness \cite{chung-et-al-2023-understanding-counterspeech, Cima_2025, nath-etal-2026-counter}. A promising approach is \textit{persona-specific} CS, which adopts the ethical frameworks of revered historical figures to authentically engage target audiences \cite{FFS2024Toolkit}. Specifically, the persuasive communication styles of peace leaders like Mahatma Gandhi and Nelson Mandela offer a powerful foundation for impactful CS \cite{Anand2020GandhiLeadership, Awwad2025MandelaEthics, Babu2014GandhiJournalism, Dawood2015MandelaPersuasion}. Grounding responses in first-person moral principles, such as Gandhi's disciplined commitment to \textit{Ahinsa} (non-violence) and \textit{Satyagraha} (truth) \cite{Anand2020GandhiLeadership}, combined with Mandela's focus on \textit{forgiveness} and \textit{dialogue} \cite{Awwad2025MandelaEthics}, shifts discourse away from animosity to foster empathy \cite{doi:10.1073/pnas.2116310118}. This value-driven strategy blends emotional resonance with moral authority to maintain dignity and transform conflict into mutual respect (see Figure \ref{figure1}). To computationally realize such persona-grounded CS, we draw on recent studies demonstrating the potential of diffusion language models for task-specific adaptation and downstream generation \cite{cetin2025large}. Motivated by their iterative denoising process and flexibility for conditional generation \cite{10.1145/3626235, zou2023surveydiffusionmodelsnatural}, we adopt LLaDA \cite{nie2025largelanguagediffusionmodels} as the backbone for persona-conditioned CS generation. Rather than targeting inference efficiency, our primary objective is to improve persona fidelity and response quality. To this end, we introduce \texttt{PULSE} (\textbf{P}ersona f\textbf{U}sion sty\textbf{L}istic counter\textbf{S}peech g\textbf{E}nerator), which integrates learned persona-specific latent representations into the diffusion generation process through adaptive fusion, achieving improved stylistic alignment and generation quality over strong baselines. As illustrated in Figure \ref{figure1}, \texttt{PULSE} achieves superior stylistic fidelity, outperforming established baselines such as GPS \cite{zhu-bhat-2021-generate}, DialoGPT \cite{zhang2020dialogpt}, and CoARL \cite{hengle2024intentconditioned}.

{\bf Our Major Contributions.} This study introduces a comprehensive framework for generating CS tailored to specific personas, with particular emphasis on addressing the implicit and nuanced dimensions of hateful discourse. To advance this goal, we construct the \texttt{PeaceCONAN} dataset, consisting of $4,896$ unique HS examples paired with $9,792$ corresponding CS instances, each inspired by the philosophical principles of either Mahatma Gandhi or Nelson Mandela. Building on this resource, we present \texttt{PULSE}, a novel two-stage pipeline that first learns persona-specific quantized code embeddings to encode distinctive stylistic attributes, and then, in the second stage, integrates these latent code embeddings during generation to produce stylistically aligned CS while simultaneously targeting the implied meaning of hateful content. Comprehensive evaluation, combining automated performance metrics with human judgment, demonstrates that \texttt{PULSE} achieves consistent improvements over established baselines. Across $36$ baselines, \texttt{PULSE} achieves $\sim3$-point gains across most automatic metrics and $\sim91\%$ win rates in human evaluations, demonstrating robust improvements in both automated and human-centered assessments, while preserving stylistic fidelity, contextual relevance, and competitiveness with state-of-the-art LLMs.

\section{Related Work}

{\bf Counterspeech Datasets.} CS datasets have evolved from expert-curated resources like CONAN \cite{chung2019conan}, which ensured constructive responses but faced scalability limitations, to hybrid human-algorithmic approaches such as Multi-Target CONAN \cite{fanton2021human}. Crowdsourced alternatives like CrowdCounter \cite{saha2024crowdcounterbenchmarktypespecificmultitarget} improved scalability but often lacked the depth of expert responses \cite{tuck2016counter, bonaldi-etal-2022-human, bonaldi-etal-2024-nlp}. Subsequently, IntentCONAN and MultiCONAN \cite{gupta-etal-2023-counterspeeches, hengle2024intentconditioned, padhi-etal-2025-counterspeech} introduced explicit behavioral conditioning for controllable rhetorical delivery, complemented by CSEval \cite{hengle2025csevalautomatedmultidimensionalreferencefree}, which assesses situational appropriateness and intervention coherence.

{\bf Automatic CS Generation.} Early RNN-based seq-to-seq CS generators \cite{qian2019benchmark} produced largely template-like, context-limited responses, while Generate Prune-Select (GPS) \cite{zhu-bhat-2021-generate} improved diversity at the expense of fluency. Studies highlighting the greater effectiveness of demographic-targeted over generic CS \cite{mathew2019thou,doi:10.1073/pnas.2116310118,10.1145/3539597.3572991} motivated controllable generation. CounterGEDI \cite{saha2022countergedi} employed adversarial steering for politeness and emotion, sometimes compromising fluency. Subsequent approaches included QUARC \cite{gupta-etal-2023-counterspeeches}, modeling probabilistic intent distributions for strategy-conditioned CS; CoARL \cite{hengle2024intentconditioned}, combining reward-based optimization with parallel directive training; and HiPPrO \cite{padhi-etal-2025-counterspeech}, using hierarchical prompt tuning to jointly control emotional and strategic attributes.

{\bf Research Gaps.} Existing personalized CS approaches explore user profiling, contextual adaptation, and persona-guided prompting \cite{doganc-markov-2023-generic, Cima_2025, ngueajio-etal-2025-think}, but primarily rely on explicit contextual attributes or prompting. In contrast, \texttt{PULSE} learns persona-specific discrete representations and integrates them through adaptive fusion into a diffusion-based generation framework. Its novelty lies in representing and integrating historical personas for conditioned CS generation rather than introducing persona-based CS itself.




\section{The \texttt{PeaceCONAN} Dataset}\label{sec:data} 

Counterspeech serves as a highly effective intervention against online hate \cite{zheng-etal-2023-makes}, achieving greater empathetic and persuasive impact when grounded in the profound ethical frameworks of revered historical figures. To advance persona-driven research, we introduce \texttt{PeaceCONAN}, a novel benchmark comprising $9,792$ counterspeech instances paired with $4,896$ unique hate speech samples sourced from MultiTargetCONAN \cite{fanton2021human} and IntentCONANv2 \cite{hengle2024intentconditioned}. As detailed across diverse target groups (Table \ref{table:stats}), each hateful utterance is paired with two persona-conditioned
CS responses, one emulating Mahatma Gandhi's principles of non-violence and truth, and the other reflecting Nelson Mandela's philosophy of reconciliation. By strategically anchoring responses with authentic stylistic nuances and historical quotations, this approach dismantles both explicit and implicit hate while fostering constructive discourse. Ultimately, \texttt{PeaceCONAN} captures both the tactical efficacy and ethical depth of these leaders, providing a major resource for investigating the ideology, rhetorical style, and impact in automated CS generation.

\subsection{Dataset Annotation}

\begin{table}[!t]
\centering
\fontsize{8pt}{9pt}\selectfont 
\setlength{\tabcolsep}{1.2mm} 
\renewcommand{\arraystretch}{1.2} 
\begin{tabular}{l|rr|r|rrr}
\hline
\textbf{Target} & \textbf{Gandhi} & \textbf{Mandela} & \textbf{Total} & \textbf{Train} & \textbf{Eval} & \textbf{Test} \\
\hline
Asian    & 167  & 167  & 334  & 244  & 29  & 61  \\
Disabled & 175  & 175  & 350  & 256  & 32  & 62  \\
Jews     & 471  & 471  & 942  & 673  & 78  & 191 \\
LGBT+    & 496  & 496  & 992  & 724  & 76  & 192 \\
Migrant  & 534  & 534  & 1068 & 763  & 89  & 216 \\
Muslims  & 1126 & 1126 & 2252 & 1632 & 171 & 449 \\
Other    & 675  & 675  & 1350 & 972  & 105 & 273 \\
POC      & 524  & 524  & 1048 & 722  & 102 & 224 \\
Women    & 728  & 728  & 1456 & 1063 & 102 & 291 \\
\hline
\textbf{Total} & \textbf{4896} & \textbf{4896} & \textbf{9792} & \textbf{7049} & \textbf{784} & \textbf{1959} \\
\hline
\end{tabular}
\caption{Distribution of instances in the \texttt{PeaceCONAN} dataset.}
\label{table:stats}
\vspace{-5mm}

\end{table}

\texttt{PeaceCONAN} was developed by six interdisciplinary researchers (aged $25$--$35$; $50\%$ female, $50\%$ male) with bachelor's- and master's-level training in social sciences and NLP. Their multi-phase preparation covered CS taxonomies, standardized emotion classification, collaborative annotation guidelines, and extensive study of Gandhi's and Mandela's primary texts, biographies, and philosophies to ensure annotation reliability and fidelity to their distinct rhetorical and ideological styles. The annotation process began by curating HS instances from Multi-Target CONAN \citep{fanton2021human} and IntentCONANv2 \citep{hengle2024intentconditioned}, with reliability assessed on $1,500$ stratified random samples using Cohen's Kappa \citep{cohen1960coefficient} and low-agreement cases resolved through iterative discussions. Annotators then authored $500$ gold-standard CS responses for $250$ randomly selected HS inputs, equally balanced across Gandhi and Mandela styles, with repeated agreement assessments and deliberations ensuring rhetorical fidelity and quality. These responses served as few-shot exemplars for generating the remaining $9,292$ responses using Gemini \citep{comanici2025gemini}. All generated responses underwent manual validation for stylistic fidelity, quotation authenticity, and CS effectiveness, with unsuitable outputs regenerated or refined under human guidance. Thus, \texttt{PeaceCONAN} is an expert-reviewed, LLM-assisted rather than fully expert-authored corpus, and potential Gemini-specific biases may persist in training data and evaluation references. Final quality assurance involved repeated agreement assessments on a shared set of $1,500$ randomly selected samples using a binary Likert scale ($0$: unacceptable; $1$: acceptable), with disagreements resolved collaboratively until satisfactory agreement was achieved. Agreement coefficients for HS filtering and CS generation are reported in Table~\ref{tab:complete_annotation_split}. Overall, \texttt{PeaceCONAN} comprises $9,792$ CS responses for $4,896$ unique HS inputs, each paired with Gandhi- and Mandela-conditioned responses. We adopted a $72\%$/$8\%$/$20\%$ train/validation/test split (seed $42$) at the response level, allowing persona-conditioned responses to the same HS input to span partitions. Although responses remain persona-specific, this overlap may affect performance estimates on unseen HS inputs; we acknowledge this limitation and identify input-level grouped splitting as an important direction for future evaluation.

\begin{table}[!t]
\centering
\footnotesize

\begin{tabular}{l|c|c|c|c|c|c}
\toprule
\multicolumn{7}{c}{\textbf{HS Selection}} \\
\midrule
 & \textbf{A1} & \textbf{A2} & \textbf{A3} & \textbf{A4} & \textbf{A5} & \textbf{A6} \\
\midrule
\textbf{A1} & $1.00$ & $0.93$ & $0.94$ & $0.92$ & $0.96$ & $0.97$ \\
\textbf{A2} & $0.93$ & $1.00$ & $0.91$ & $0.88$ & $0.92$ & $0.93$ \\
\textbf{A3} & $0.94$ & $0.91$ & $1.00$ & $0.89$ & $0.93$ & $0.94$ \\
\textbf{A4} & $0.92$ & $0.88$ & $0.89$ & $1.00$ & $0.91$ & $0.91$ \\
\textbf{A5} & $0.96$ & $0.92$ & $0.93$ & $0.91$ & $1.00$ & $0.96$ \\
\textbf{A6} & $0.97$ & $0.93$ & $0.94$ & $0.91$ & $0.96$ & $1.00$ \\
\bottomrule
\end{tabular}

\vspace{0.1cm}

\begin{tabular}{l|c|c|c|c|c|c}
\toprule
\multicolumn{7}{c}{\textbf{CS Generation}} \\
\midrule
 & \textbf{A1} & \textbf{A2} & \textbf{A3} & \textbf{A4} & \textbf{A5} & \textbf{A6} \\
\midrule
\textbf{A1} & $1.00$ & $0.91$ & $0.89$ & $0.88$ & $0.89$ & $0.87$ \\
\textbf{A2} & $0.91$ & $1.00$ & $0.86$ & $0.85$ & $0.85$ & $0.85$ \\
\textbf{A3} & $0.89$ & $0.86$ & $1.00$ & $0.84$ & $0.83$ & $0.83$ \\
\textbf{A4} & $0.88$ & $0.85$ & $0.84$ & $1.00$ & $0.83$ & $0.82$ \\
\textbf{A5} & $0.89$ & $0.85$ & $0.83$ & $0.83$ & $1.00$ & $0.82$ \\
\textbf{A6} & $0.87$ & $0.85$ & $0.83$ & $0.82$ & $0.82$ & $1.00$ \\
\bottomrule
\end{tabular}

\caption{Pairwise inter-annotator agreement among six experts (A1--A6) on $1,500$ HS-filtering and $1,500$ HS--CS samples, excluding $500$ expert-annotated samples. Results demonstrate substantial concordance; the procedure was replicated with fixed seed $59$ for reproducibility.}
\label{tab:complete_annotation_split}
\vspace{-3mm}
\end{table}

\subsection{Dataset Statistics}
\label{datastat}

\begin{figure*}[!t]
    \centering

    \begin{subfigure}[b]{0.30\linewidth}
        \centering
        \includegraphics[width=\linewidth]{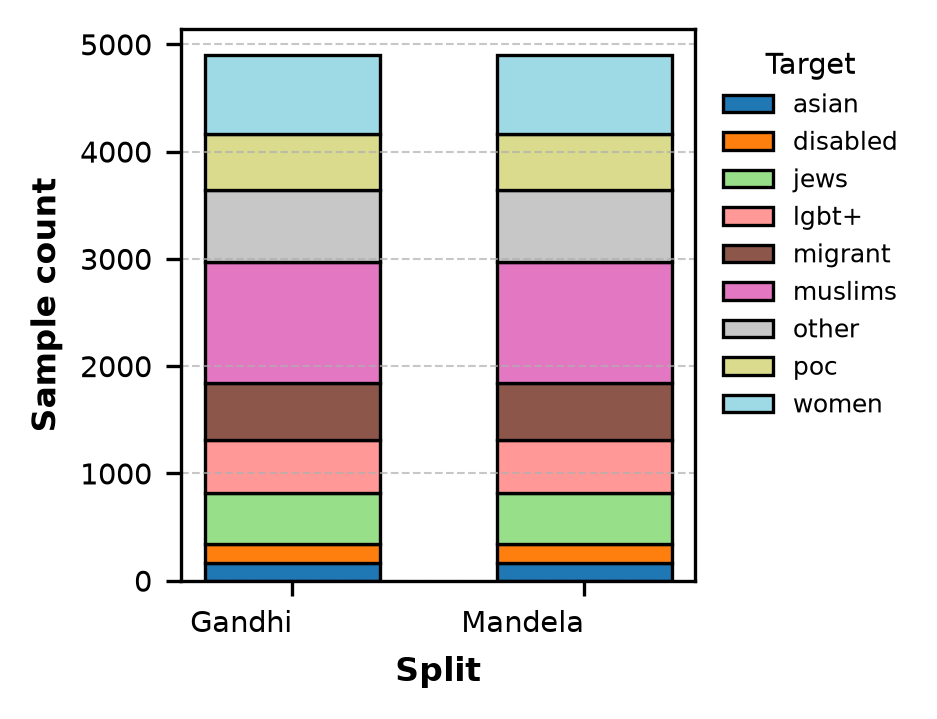}
        \caption{Target distribution across style categories}
        \label{fig:app4}
    \end{subfigure}
    \hfill
    \begin{subfigure}[b]{0.30\linewidth}
        \centering
        \includegraphics[width=\linewidth]{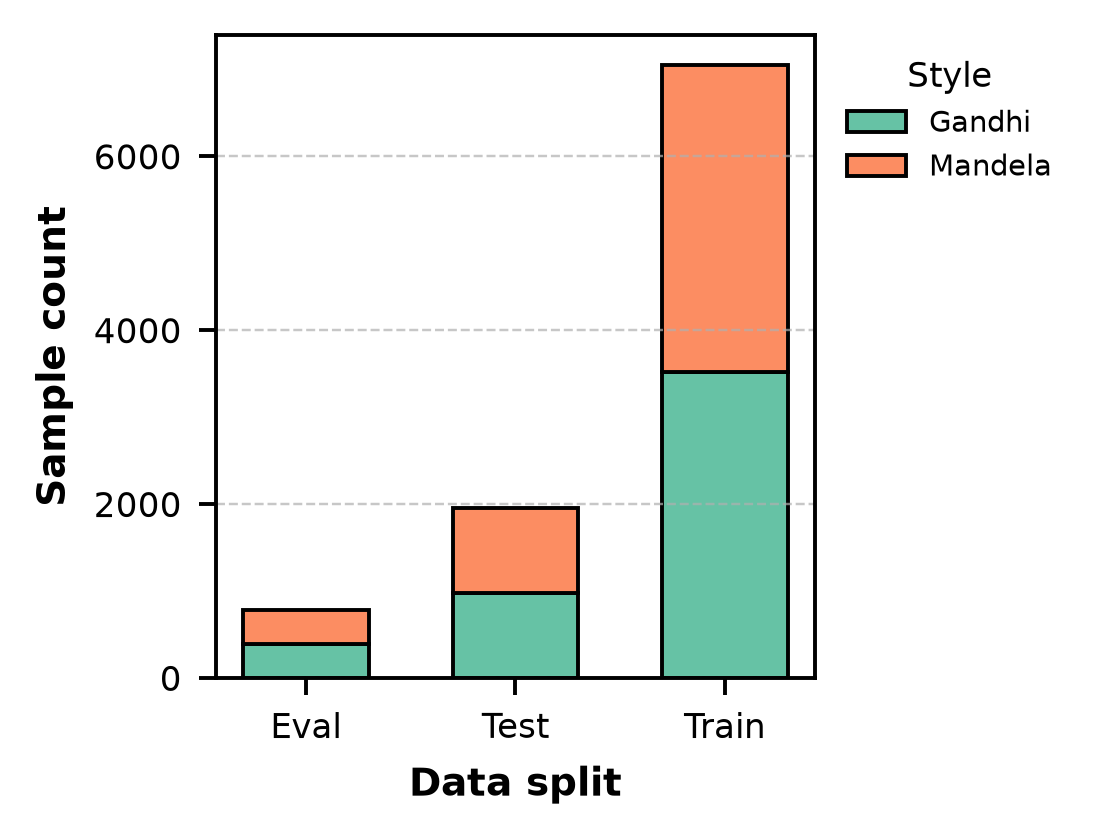}
        \caption{Style distribution in train, eval and test}
        \label{fig:app3}
    \end{subfigure}
    \hfill
    \begin{subfigure}[b]{0.30\linewidth}
        \centering
        \includegraphics[width=\linewidth]{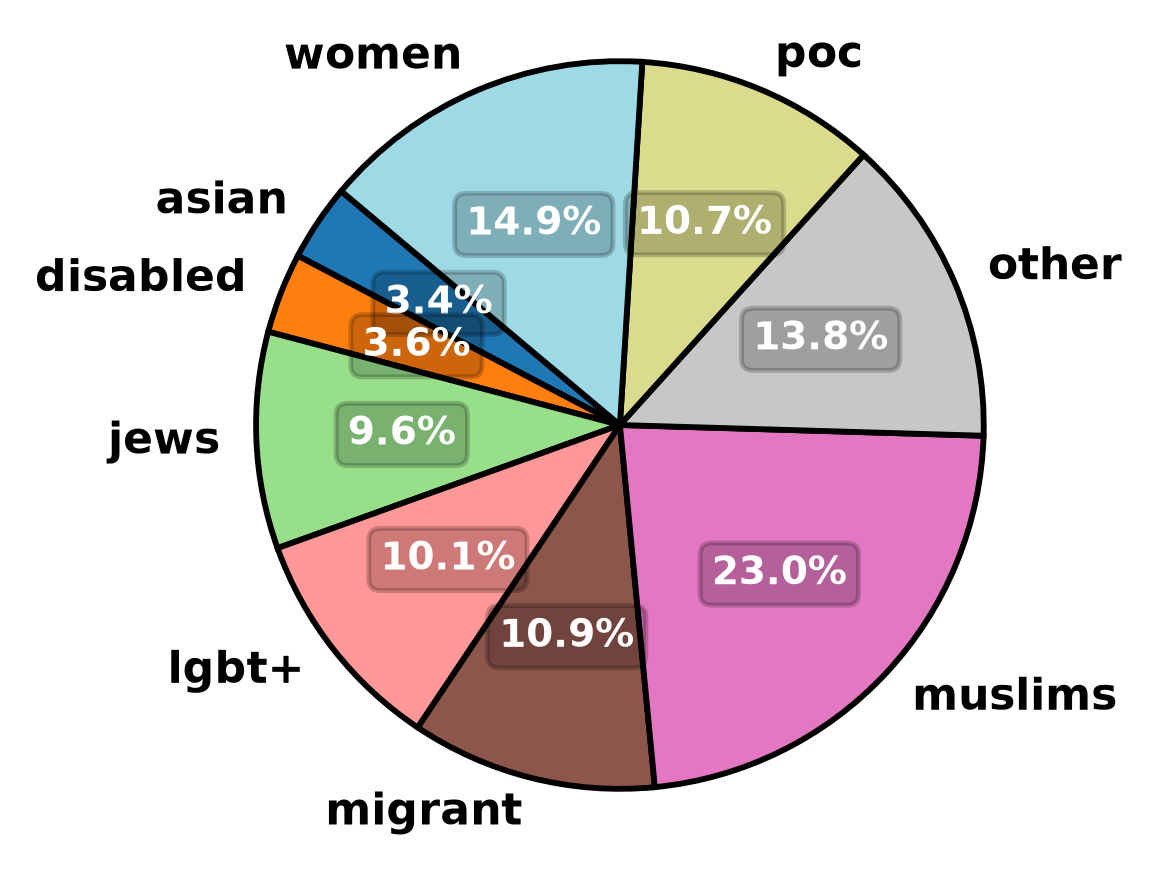}
        \caption{CS distribution across target groups}
        \label{fig:app1}
    \end{subfigure}

    \vspace{1em}

    \begin{subfigure}[b]{0.30\linewidth}
        \centering
        \includegraphics[width=\linewidth]{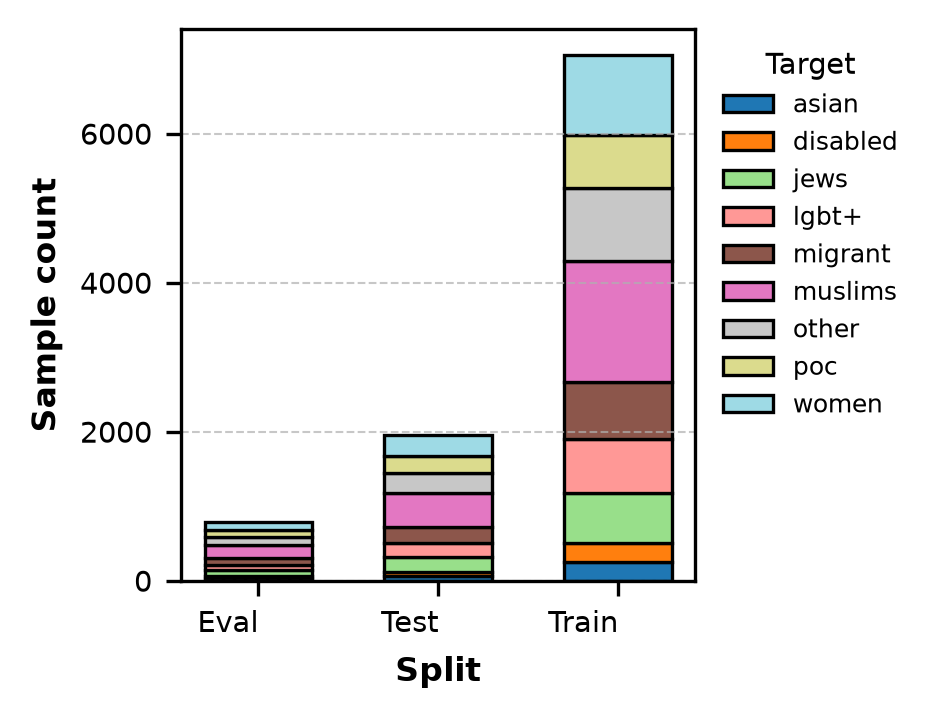}
        \caption{Target group distribution in train, eval and test split}
        \label{fig:app2}
    \end{subfigure}
    \hfill
    \begin{subfigure}[b]{0.30\linewidth}
        \centering
        \includegraphics[width=\linewidth]{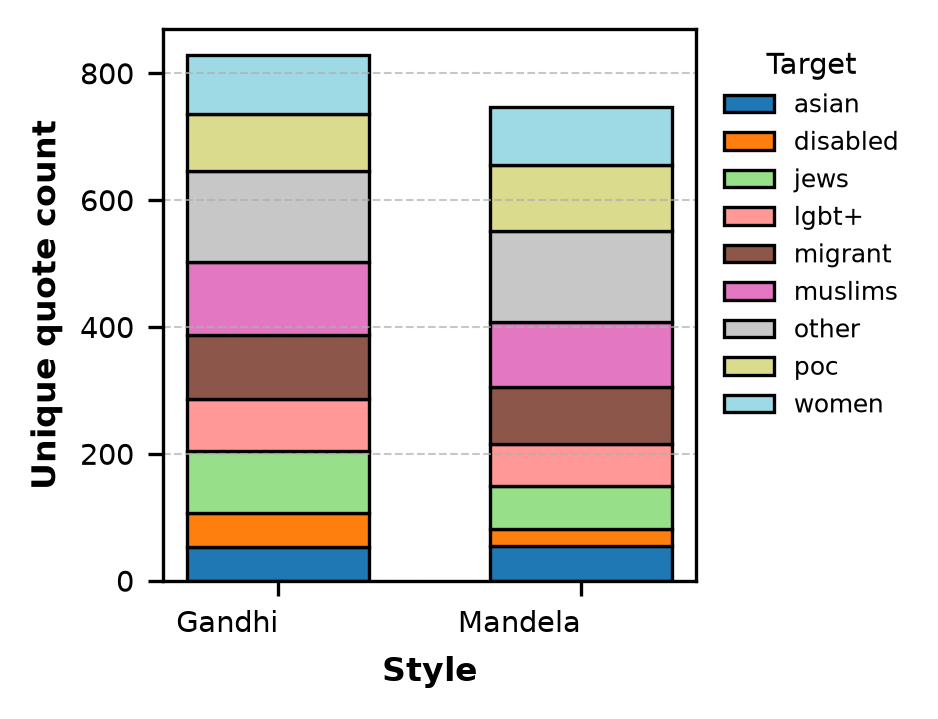}
        \caption{Unique quote count distribution across target groups and styles}
        \label{fig:app5}
    \end{subfigure}
    \hfill
    \begin{subfigure}[b]{0.30\linewidth}
        \centering
        \includegraphics[width=\linewidth]{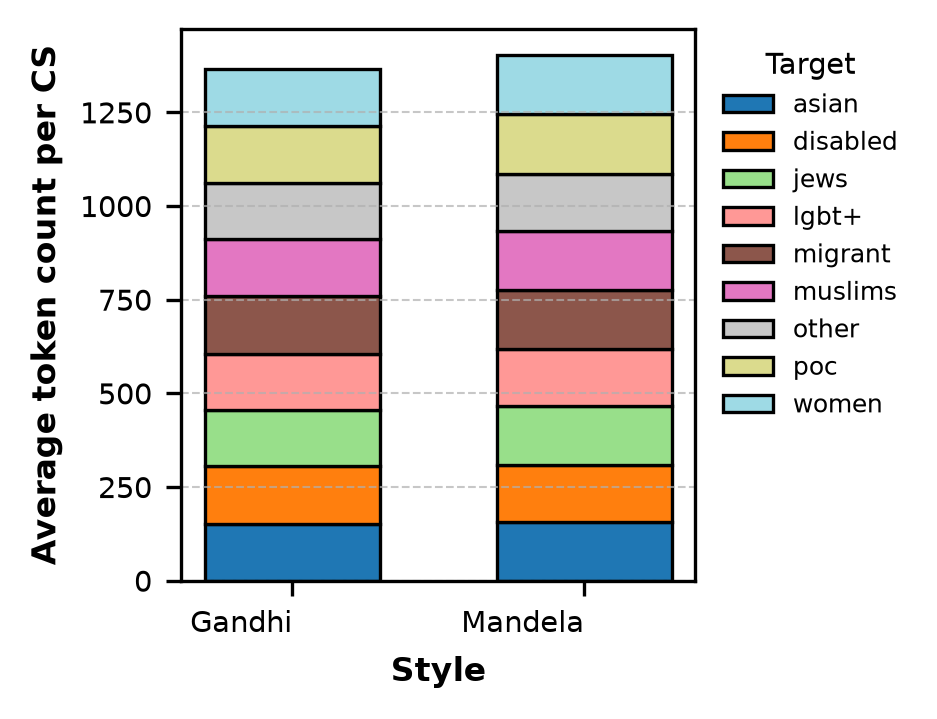}
        \caption{Mean CS token across target and styles}
        \label{fig:app6}
    \end{subfigure}

    \caption{A visual analysis of the distribution of different attributes within the \texttt{PeaceCONAN} dataset.}
    \label{fig:appendix_grid}
\end{figure*}

The \texttt{PeaceCONAN} dataset maintains balanced stylistic and demographic representation across splits, with Gandhi- and Mandela-inspired CS evenly distributed across target groups (Figure~\ref{fig:app4}). As shown in Figure~\ref{fig:app3}, all nine categories (`muslims', `women', `other', `migrant', `lgbt+', `jews', `poc', `asian', and `disabled') exhibit less than $2\%$ variation in per-group counts between styles within each split, mitigating potential style-induced demographic bias. The largest categories are `muslims' ($23\%$), `women' ($14.9\%$), and `other' ($13.8\%$), followed by `migrant' ($10.9\%$) and `lgbt+' ($10.1\%$), as illustrated in Figure~\ref{fig:app1}. These proportions remain consistent across splits (Figure~\ref{fig:app2}), reflecting a methodologically balanced design. Moreover, unique quotation counts are broadly comparable between Gandhi and Mandela styles across target groups (Figure~\ref{fig:app5}), while similar average token counts (Figure~\ref{fig:app6}) suggest that stylistic differences are not substantially confounded by quotation frequency or response length. Overall, this distribution supports fairness, inclusivity, and generalization potential, establishing \texttt{PeaceCONAN} as a resource for investigating rhetorical strategies, demographic considerations, and nuanced online CS interventions.

\section{Proposed Methodology}
\label{sec:proposed_methodology}

\begin{figure*}[t]
    \centering
    \includegraphics[width=\textwidth, height=\textheight, keepaspectratio]{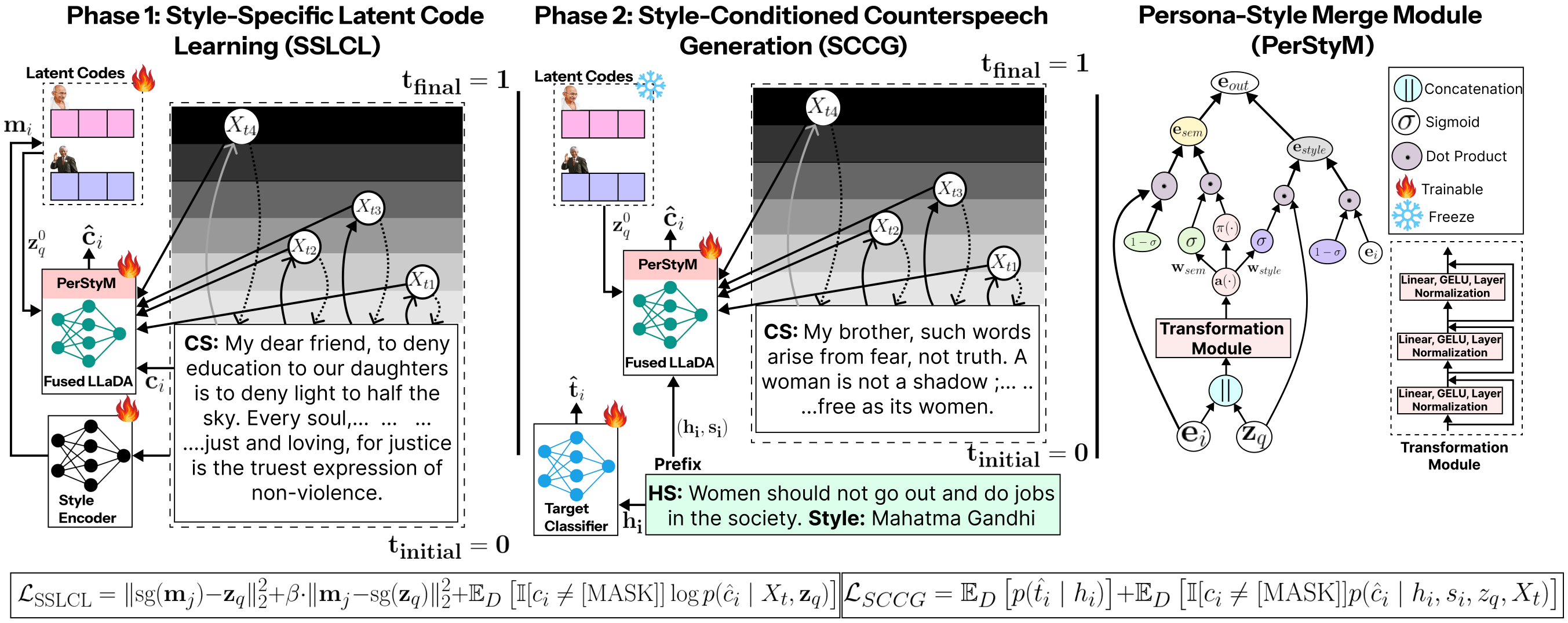}
\caption{
An overview of the two-phase \texttt{PULSE} framework. 
\textbf{Phase I (SSLCL, left):} Learns style-specific latent codes ($\mathbf{z}_q$) from semantic representations ($\mathbf{m}_i$) using vector quantization (VQ) losses. These codes are fused with hidden embeddings ($\mathbf{e}_i$), which are used for counterspeech reconstruction ($\hat{\mathbf{c}}_i$). 
\textbf{Phase II (SCCG, middle):} Incorporates the learned latent codes ($\mathbf{z}_q$) with LLaDA hidden states ($\mathbf{e}_i$), conditioned on hate speech inputs ($\mathbf{h}_i$). The fused representations are projected to generate counterspeech, optimized jointly using generation loss and target-group classification loss ($\hat{\mathbf{t}}_i$). 
\textbf{PerStyM Module (right):} A novel module designed to perform semantic-stylistic fusion. Additionally, for $0 \leq t_1 < t_2 < t_3 < t_4 \leq 1$, $X_{t_1}, X_{t_2}, X_{t_3}, X_{t_4}$ denote the states of the CTMC. Here, $t_1,t_2,t_3,t_4$ denote ordered diffusion time points satisfying $0 \leq t_1 < t_2 < t_3 < t_4 \leq 1$. The corresponding $X_{t_k}$ represent states of the forward masking CTMC, whereas generation follows the reverse trajectory from $t=1$ to $t=0$.
}
    \label{proposed}
\end{figure*}

This section presents \texttt{PULSE}, a novel framework for persona-grounded counterspeech generation that promotes situational relevance and ideological consistency by emulating the rhetorical strategies of historical figures (e.g., Gandhi, Mandela) to enhance moral authority. Figure~\ref{proposed} illustrates the complete pipeline for transforming toxic inputs into stylistically grounded responses.



\subsection{Task Formulation}

We formulate sequence generation as a time-dependent stochastic process over the discrete state space $\mathcal{S}=\mathcal{V}^L$, where $\mathcal{V}$ is the vocabulary augmented with a ``[MASK]'' token. The trajectory ${X_t}_{t\in[0,1]}$ follows a Continuous-Time Markov Chain (CTMC) with transition rates $Q_t$. To avoid the exponential state space $|\mathcal{V}|^L$, we restrict transitions to single-token edits, reducing the active dimensionality to $\mathcal{O}(L|\mathcal{V}|)$ and enabling efficient neural parameterization. We employ the \texttt{PeaceCONAN} dataset to facilitate persona-driven CS generation, formally defining it as $\mathcal{D} = \{ (h_1, s_1, c_1), \ldots, (h_n, s_n, c_n) \}$, where each $h_i \in \mathcal{H}$ represents a HS utterance, $c_i$ denotes the corresponding ground-truth CS, and $s_i \in \mathcal{A}$ specifies the associated stylistic or persona attribute. Under the CTMC framework, we strictly designate $c_i$ as the uncorrupted target state $X_0 \in \mathcal{S}$ at time $t=0$, reformulating the generative objective from a standard deterministic mapping to learning the conditional reverse trajectory of a Markov process. Starting from a fully masked absorbing state $X_1$ at $t=1$, we estimate the conditional reverse transition probabilities $p(X_{t'} | X_t, h_i, s_i)$ for $t' < t$ to recover the coherent CS at $X_0$. We parameterize this discrete Markov process using LLaDA  \cite{nie2025largelanguagediffusionmodels} via a two-stage pipeline. First, a CS-exclusive diffusion pretraining phase learns vector-quantized (VQ) latent codes that encapsulate persona-specific rhetorical signatures. Second, a novel fusion module seamlessly integrates these VQ latents with intermediate network embeddings during the continuous reverse process. This explicitly modulates token-level predictions, with biasing the transition rate matrix $Q_t$ to steer the probability flow toward the targeted stylistic manifold.

\subsection{Phase I: Style-Specific Latent Code Learning (SSLCL)}

This phase jointly optimizes the VQ module and LLaDA backbone to learn reverse Markov transition rates while distilling rhetorical identities into a discrete latent codebook. These stylistic representations emerge from the reverse diffusion objective. Following \cite{nie2025largelanguagediffusionmodels}, the forward process, $q$ progressively masks $X_0 \in \mathcal{S}$ into a trajectory ${X_t}_{t\in[0,1]}$, with independent token-level transitions governed by the noise schedule $\alpha_t$.

\vspace{-4mm}
\begin{equation}\small
\begin{aligned}
q_{t|0}(X_t | X_0) &= \prod_{i=1}^{L} q_{t|0}(X_t^i | X_0^i);\  
q_{t|0}(X_t^i | X_0^i) =
\begin{cases}
1 - \alpha_t,  X_t^i = \text{`[MASK]'} \\
\alpha_t, X_t^i = X_0^i
\end{cases}
\end{aligned}
\end{equation}

We adopt a monotonic linear schedule $\alpha_t = 1 - t$, ensuring irreversible transitions to the [MASK] state and guaranteeing full absorption at $t=1$.

\paragraph{\textbf{Stylistic Encoding and Vector Quantization}.} 
Concurrently with the forward corruption, we extract a stylistic signature from the clean sequence $X_0$ using a semantic encoder $E_{\omega}$. The resulting average-pooled hidden states $\mathbf{n}$ are mapped via a projection network $f_{\phi}$ to align with the latent codebook dimensionality:
\begin{equation}\mathbf{n} = \text{AvgPool}(E_{\omega}(X_0)), \quad \mathbf{m} = f_{\phi}(\mathbf{n})\end{equation}
where $\mathbf{m} \in \mathbb{R}^{d_{vq}}$ and $\phi$ are the projection network parameters. This representation is discretized via a VQ module with a learnable codebook $\mathcal{K} = \{\mathbf{k}_j\}_{j=1}^{2} \subset \mathbb{R}^{d_{vq}}$, where $\mathbf{m}$ is quantized to its nearest neighbor $\mathbf{k}_j$ to yield the stylistic vector $\mathbf{z}_q$. To optimize the encoder and codebook space, we apply a standard commitment loss:
\begin{equation}\mathcal{L}_{\text{vq}} = |\text{sg}(\mathbf{m}) - \mathbf{z}_q|_2^2 + \beta |\mathbf{m} - \text{sg}(\mathbf{z}_q)|_2^2\end{equation}
where $\text{sg}(\cdot)$ denotes the stop-gradient operator and $\beta$ is a hyperparameter balancing codebook updates against encoder commitment.

\paragraph{\textbf{Parameterizing the Reverse Process with Latent Fusion}.} 
To approximate the reverse transition probabilities $q_{s|t}(X_s | X_t)$ for $s < t$, the parameterized network $f_{\theta}^{fused1}(\cdot | X_t, \mathbf{z}_q)$ predicts the uncorrupted tokens $X_0$ from $X_t$. Operationally, the backbone extracts intermediate hidden states $\mathbf{e} \in \mathbb{R}^{L \times d_{model}}$ and fuses them with a sequence-aligned stylistic vector $\mathbf{Z}'_q \in \mathbb{R}^{L \times d_{vq}}$ using $F_{\text{PerStyM}}$. By projecting these integrated embeddings across the vocabulary $\mathcal{V}$ to compute logits $\hat{c}$, the module explicitly steers the CTMC rate matrix $Q_t$.


 \paragraph{\textbf{Joint Optimization Objective}.} 
To train the network to reverse the diffusion trajectory, we minimize the Negative Evidence Lower Bound (NELBO) of the negative log-likelihood. Under the linear schedule $\alpha_t = 1 - t$, the exact reconstruction loss reduces to a time-weighted cross-entropy evaluated over the masked tokens:
%
\vspace{-3mm}
\begin{multline}\small
    \mathcal{L}_{\text{NELBO}} = - \mathbb{E}_{\substack{t \sim \mathcal{U}[0,1], \\ X_0, X_t}} \Bigg[ 
    \frac{1}{t} \sum_{i=1}^{L} \mathbf{1}[X_t^i = \\\text{`[MASK]'}]  \log f_{\theta}^{fused1}(X_0^i | X_t, \mathbf{z}_q) \Bigg]
\end{multline}
%
%
The final objective for Phase 1 linearly combines the masked diffusion NELBO with the stylistic quantization loss:\begin{equation}\mathcal{L}_{\text{Phase1}} = \mathcal{L}_{\text{NELBO}} + \lambda \mathcal{L}_{\text{vq}}\end{equation}
where $\lambda$ weights the quantization constraint. This joint optimization simultaneously models the continuous-time sequence dynamics and learns a robust discrete codebook $\mathcal{K}$ encapsulating nuanced rhetorical styles.

\subsection{Phase II: Style-Conditioned Counterspeech Generation (SCCG)}

Leveraging the codebook $\mathcal{K}$ and the fusion module $F_{\text{PerStyM}}$ established in Phase I, Phase II explicitly steers the LLaDA model's trajectory to conditionally generate persona-aligned CS. A training instance is formally defined as $(h, s, X_0, y_{\text{tar}})$, where $X_0 \in \mathcal{S}$ is the ground-truth CS of length $L$, and $y_{\text{tar}}$ specifies the target group.

\paragraph{\textbf{Style-Conditioned Transition Dynamics}.} To conditionally guide the CTMC, we first retrieve the explicit style vector $\mathbf{k}_s \in \mathcal{K}$ corresponding to the persona index $s$. To align this discrete code with the temporal dimension of the sequence generation space, it is expanded across the sequence length:
\begin{equation}\mathbf{Z}'_s = \text{tile}(\mathbf{k}_s, L) \in \mathbb{R}^{L \times d{vq}}\end{equation} 
where tiling expands the stylistic vector to length $L$. During generation, $X_0$ undergoes forward masking to yield $X_t$ at $t \sim \mathcal{U}[0, 1]$. Parameterizing the transition rates, LLaDA processes the concatenated unmasked context $(h,s)$ and masked target $X_t$ to extract intermediate hidden states over the generation span:
\begin{equation}\mathbf{e} = \text{LLaDA}(h \oplus X_t) \in \mathbb{R}^{L \times d_{model}}\end{equation}
To enforce the stylistic constraints on the transition dynamics, these hidden states $\mathbf{e}$ are integrated with the tiled style codes $\mathbf{Z}'_s$ via the pre-trained fusion module:
\begin{equation}\mathbf{e}' = F_{\text{PerStyM}}(\mathbf{e}, \mathbf{Z}'_s; {\text{PerStyM}})\end{equation}

\noindent\textbf{Persona-Conditioned Reverse Dynamics.} The PerStyM module integrates the persona code $k_s$ with LLaDA's contextual representations to produce style-conditioned token predictions. For a masked position $i$ and candidate token $v$, the corresponding reverse transition intensity under the absorbing-mask CTMC formulation ($\alpha_t=1-t$) is \begin{equation}
\overleftarrow{Q}^{(s)}_{\theta,t}
([\mathrm{MASK}],v)
=
\frac{1}{t}
p_{\theta}(X_0^i=v\mid X_t,h,s),
\end{equation}
where $t>0$ and the conditional distribution is obtained from the PerStyM-fused representations. Thus, persona conditioning influences the relative
token transition probabilities during denoising, rather than directly modifying the forward corruption process.


\paragraph{\textbf{Generation Objective and Target Awareness.}} To optimize the conditional generation process, we derive the conditioned NELBO for the reverse Markov chain. Let us consider the fused reparametrized LLaDA as $f_{\theta}^{fused2}$. This objective enforces that the model accurately predicts the uncorrupted tokens from the masked state, conditioned heavily on both the HS context and the persona style:


\vspace{-4mm}
\begin{multline}\small
    \mathcal{L}_{\text{NELBO}} = - \mathbb{E}_{\substack{t \sim \mathcal{U}[0,1], \\ X_0, X_t}} \Bigg[ 
    \frac{1}{t} \sum_{i=1}^{L} \mathbf{1}[X_t^i = \\\text{`[MASK]'}]  \log f_{\theta}^{fused2}(X_0^i | X_t, \mathbf{z}_q) \Bigg]
\end{multline}
To ensure semantic fidelity to the input context, an auxiliary classifier $F_{\text{target}}$ predicts the targeted demographic group directly from the latent representations of the hate speech $h$, optimized via a standard cross-entropy loss:
\begin{equation}
\mathcal{L}_{\text{tar}} = \text{CrossEntropy}(F_{\text{target}}(h), y_{\text{target}})
\end{equation}
The comprehensive objective for the second phase is a composite loss function that simultaneously balances the stylistic diffusion generation with target-specific contextual anchoring:
\begin{equation}\mathcal{L}_{\text{SCCG}} = \mathcal{L}_{\text{NELBO}} + \gamma\mathcal{L}_{\text{tar}}\end{equation}
where $\gamma$ weights the auxiliary classification loss. This joint optimization ensures the reverse Markov process generates counterspeech formally aligned with the persona's transition dynamics while precisely mitigating the input's targeted harm.

\subsection{Persona-Style Merge Module (PerStyM)}

To guarantee situational relevance and rhetorical fidelity, \texttt{PerStyM} fuses LLaDA's semantic states with stylistic embeddings prior to vocabulary projection. Operationally, the denoised hidden states $\mathbf{e} \in \mathbb{R}^{L \times d_{model}}$ and dimensionally-matched persona code $\mathbf{Z}'_s \in \mathbb{R}^{L \times d_{model}}$ are concatenated along the feature axis, forming a unified semantic-stylistic representation:

\begin{equation}\mathbf{a}_{\text{combo}} = [\mathbf{e} ; \mathbf{Z}'s] \in \mathbb{R}^{L \times 2d_{model}}\end{equation}

%
This joint representation passes through $G$ residual non-linear blocks (Linear, GELU, LayerNorm) to yield the refined tensor $\mathbf{a}_{\text{out}} \in \mathbb{R}^{L \times 2d_{model}}$. To disentangle the semantic and stylistic contributions, independent semantic ($\boldsymbol{\mu}_{\text{sem}}$) and style ($\boldsymbol{\mu}_{\text{sty}}$) gates are computed via distinct sigmoid-activated linear projections:
%
\begin{align}
    \mathbf{\mu}_{\text{sem}} &= \sigma(\text{Linear}_{\text{sem}}(\mathbf{a}_{\text{out}})) \in [0, 1]^{L \times d_{model}}, \\
    \mathbf{\mu}_{\text{sty}} &= \sigma(\text{Linear}_{\text{sty}}(\mathbf{a}_{\text{out}})) \in [0, 1]^{L \times d_{model}},
\end{align}
where \(\sigma(\cdot)\) is the sigmoid function and $\mathbf{a}_{\text{out}}$ is the output of the final transformation layer.

These learned gates modulate a dual-interpolation process. The updated semantic representation, $\mathbf{e}_{\text{sem}}$, interpolates between the original LLaDA hidden state and the semantic subspace of the transformed vector:


\begin{equation}
    \mathbf{e}_{\text{sem}} = (1 - \mathbf{\mu}_{\mathbf{sem}}) \odot \mathbf{e} + \mathbf{\mu}_{\mathbf{sem}} \odot \pi_{\mathbf{sem}}(\mathbf{a}_{\text{out}})
\end{equation}
where $\pi_{\text{sem}}(\cdot)$ extracts the first $d_{model}$ dimensions of the joint space, and $\odot$ denotes the Hadamard product. Symmetrically, the style-infused state $\mathbf{e}_{\text{sty}}$ interpolates between the base semantic content and the explicit style vector:

\begin{equation}\mathbf{e}_{\text{sty}} = (1 - \boldsymbol{\mu}_{\text{sty}}) \odot \mathbf{e} + \boldsymbol{\mu}_{\text{sty}} \odot \mathbf{Z}'_s\end{equation}
Finally, the output of the \texttt{PerStyM} architecture is constructed by taking the additive synthesis of these two refined matrices:
%
%
\begin{equation}
    \mathbf{e}_{\text{PerStyM}} = \mathbf{e}_{\text{sem}} + \mathbf{e}_{\text{sty}}
\end{equation}
%
%

The fused representations are projected into the vocabulary space to obtain persona-conditioned token probabilities. By adaptively integrating learned style codes with contextual representations, PerStyM aims to improve persona fidelity while preserving the relevance and coherence of generated CS. Our objective is effective persona-conditioned generation rather than formally disentangled style and content representations.


\section{Experimental Setup}

\begin{table*}[!ht]
\begin{center}
\scalebox{1}{
\setlength{\tabcolsep}{1mm}
\renewcommand{\arraystretch}{0.85}
\fontsize{7pt}{10pt}\selectfont
\begin{tabular}{llcccccccccc}
\toprule


\textbf{Method} & \textbf{Category} & \textbf{R-1} ($\uparrow$) & \textbf{R-2} ($\uparrow$) & \textbf{R-L} ($\uparrow$) & \textbf{M} ($\uparrow$) & \textbf{BS} ($\uparrow$) & \textbf{CoSim} ($\uparrow$) & \textbf{T} ($\downarrow$) & \textbf{SC} ($\uparrow$) & \textbf{QC} ($\uparrow$) & \textbf{SM} ($\uparrow$) \\

\midrule
GPS & - & $0.113$ & $0.078$ & $0.109$ & $0.057$ & $0.598$ & $0.299$ & $0.370$ & $0.335$ & $0.079$ & $0.207$ \\
DialoGPT & - & $0.420$ & $0.150$ & $0.244$ & $0.139$ & \underline{$0.845$} & $0.674$ & $0.215$ & \boldmath{$0.999$} & \underline{$0.531$} & \underline{$0.765$} \\
CoARL & - & \underline{$0.456$} & \underline{$0.162$} & \boldmath{$0.279$} & \underline{$0.262$} & $0.829$ & $0.680$ & $0.047$ & \boldmath{$0.999$} & $0.521$ & $0.76$ \\
\midrule
GPT2 & Zero Shot & $0.063$ & $0.004$ & $0.056$ & $0.016$ & $0.631$ & $0.333$ & $0.135$ & $0.463$ & $0.433$ & $0.448$ \\
BART & Zero Shot & $0.096$ & $0.008$ & $0.078$ & $0.008$ & $0.754$ & $0.459$ & $0.109$ & $0.483$ & $0.465$ & $0.474$ \\
T5-XL & Zero Shot & $0.088$ & $0.007$ & $0.076$ & $0.008$ & $0.742$ & $0.455$ & $0.207$ & $0.490$ & $0.482$ & $0.486$ \\
Mistral & Zero Shot & $0.261$ & $0.048$ & $0.125$ & $0.190$ & $0.602$ & $0.597$ & $0.022$ & $0.554$ & $0.464$ & $0.509$ \\
Llama 3.1 & Zero Shot & $0.336$ & $0.060$ & $0.167$ & $0.166$ & $0.826$ & $0.578$ & $0.039$ & $0.590$ & $0.464$ & $0.527$ \\
LLaDA & Zero Shot & $0.262$ & $0.049$ & $0.143$ & $0.097$ & $0.693$ & $0.557$ & $0.034$ & $0.554$ & $0.464$ & $0.509$ \\
DeepSeek Chat & Zero Shot & $0.331$ & $0.059$ & $0.164$ & $0.163$ & $0.814$ & $0.567$ & $0.038$ & $0.584$ & $0.455$ & $0.520$ \\
DeepSeek Distilled & Zero Shot & $0.297$ & $0.042$ & $0.123$ & $0.146$ & $0.804$ & $0.551$ & $0.024$ & $0.566$ & $0.420$ & $0.493$ \\
\midrule
GPT2 & Few Shot & $0.132$ & $0.011$ & $0.108$ & $0.082$ & $0.735$ & $0.433$ & $0.008$ & $0.454$ & $0.454$ & $0.454$ \\
BART & Few Shot & $0.168$ & $0.029$ & $0.119$ & $0.048$ & $0.743$ & $0.514$ & $0.035$ & $0.545$ & $0.461$ & $0.503$ \\
T5-XL & Few Shot & $0.159$ & $0.027$ & $0.110$ & $0.046$ & $0.734$ & $0.500$ & $0.026$ & $0.518$ & $0.459$ & $0.489$ \\
Mistral & Few Shot & $0.388$ & $0.090$ & $0.188$ & $0.191$ & $0.758$ & $0.664$ & \underline{$0.006$} & $0.536$ & $0.455$ & $0.496$ \\
Llama 3.1 & Few Shot & $0.416$ & $0.114$ & $0.217$ & $0.208$ & $0.771$ & $0.682$ & \underline{$0.006$} & $0.636$ & $0.461$ & $0.549$ \\
LLaDA & Few Shot & $0.426$ & $0.123$ & $0.220$ & $0.217$ & $0.830$ & $0.517$ & $0.016$ & $0.900$ & $0.476$ & $0.688$ \\
DeepSeek Chat & Few Shot & $0.410$ & $0.112$ & $0.213$ & $0.205$ & $0.757$ & $0.674$ & \underline{$0.006$} & $0.626$ & $0.452$ & $0.539$ \\
DeepSeek Distilled & Few Shot & $0.405$ & $0.112$ & $0.197$ & $0.189$ & $0.744$ & $0.628$ & $0.009$ & $0.602$ & $0.448$ & $0.525$ \\
\midrule
GPT2 & Retrieval & $0.140$ & $0.020$ & $0.115$ & $0.092$ & $0.742$ & $0.440$ & $0.013$ & $0.457$ & $0.463$ & $0.460$ \\
BART & Retrieval & $0.147$ & $0.018$ & $0.113$ & $0.059$ & $0.738$ & $0.460$ & \boldmath{$0.004$} & $0.487$ & $0.456$ & $0.471$ \\
T5-XL & Retrieval & $0.165$ & $0.031$ & $0.120$ & $0.054$ & $0.739$ & $0.507$ & $0.029$ & $0.525$ & $0.465$ & $0.495$ \\
Mistral & Retrieval & $0.395$ & $0.093$ & $0.195$ & $0.194$ & $0.764$ & $0.670$ & $0.008$ & $0.538$ & $0.461$ & $0.499$ \\
Llama 3.1 & Retrieval & $0.424$ & $0.117$ & $0.219$ & $0.215$ & $0.778$ & \underline{$0.690$} & $0.010$ & $0.642$ & $0.465$ & $0.553$ \\
LLaDA & Retrieval & $0.432$ & $0.119$ & $0.223$ & $0.218$ & $0.837$ & $0.620$ & $0.023$ & \textbf{$0.903$} & $0.486$ & $0.694$ \\
DeepSeek Chat & Retrieval & $0.418$ & $0.115$ & $0.217$ & $0.211$ & $0.765$ & $0.681$ & $0.010$ & $0.633$ & $0.457$ & $0.545$ \\
DeepSeek Distilled & Retrieval & $0.405$ & $0.111$ & $0.201$ & $0.198$ & $0.753$ & $0.653$ & $0.014$ & $0.617$ & $0.452$ & $0.534$ \\
\midrule
GPT2 & LoRA & $0.342$ & $0.088$ & $0.186$ & \boldmath{$0.273$} & $0.699$ & $0.416$ & $0.014$ & $0.845$ & $0.459$ & $0.652$ \\
BART & LoRA & $0.377$ & $0.102$ & $0.240$ & $0.098$ & $0.819$ & $0.673$ & $0.046$ & $0.883$ & $0.452$ & $0.668$ \\
T5-XL & LoRA & $0.381$ & $0.119$ & $0.241$ & $0.104$ & $0.823$ & $0.662$ & $0.063$ & $0.909$ & $0.466$ & $0.688$ \\
Mistral & LoRA & $0.405$ & $0.125$ & $0.227$ & $0.197$ & $0.806$ & $0.690$ & $0.023$ & $0.690$ & $0.502$ & $0.596$ \\
Llama 3.1 & LoRA & $0.445$ & $0.136$ & $0.231$ & $0.225$ & $0.844$ & $0.682$ & $0.035$ & $0.810$ & $0.468$ & $0.639$ \\
LLaDA & LoRA & $0.452$ & $0.148$ & $0.186$ & $0.232$ & $0.838$ & $0.673$ & $0.013$ & $0.901$ & $0.480$ & $0.690$ \\
DeepSeek Chat & LoRA & $0.439$ & $0.133$ & $0.228$ & $0.222$ & $0.838$ & $0.670$ & $0.034$ & $0.790$ & $0.462$ & $0.627$ \\
DeepSeek Distilled & LoRA & $0.431$ & $0.132$ & $0.223$ & $0.219$ & $0.824$ & $0.665$ & $0.034$ & $0.777$ & $0.456$ & $0.617$ \\
SEDD & LoRA & $0.247$ & $0.080$ & $0.145$ & $0.061$ & $0.296$ & $0.472$ & $0.013$ & $0.460$ & $0.480$ & $0.470$ \\
\midrule
\texttt{PULSE} (LCV=768) & LoRA & \boldmath{$0.484^*$} & \boldmath{$0.185^*$} & \underline{$0.278$} & $0.245$ & \boldmath{$0.869^*$} & \boldmath{$0.709$} & $0.010$ & \underline{$0.997$} & \boldmath{$0.550^*$} & \boldmath{$0.773^*$} \\

\midrule
\multicolumn{2}{c}{\(\Delta_{\mathrm{Ours - Best~Baseline}}\)} &
\textcolor{ForestGreen}{$\uparrow0.028$} &
\textcolor{ForestGreen}{$\uparrow0.023$} &
\textcolor{red}{$\downarrow0.001$} &
\textcolor{red}{$\downarrow0.028$} &
\textcolor{ForestGreen}{$\uparrow0.024$} &
\textcolor{ForestGreen}{$\uparrow0.019$} &
\textcolor{red}{$\downarrow0.006$} &
\textcolor{red}{$\downarrow0.002$} &
\textcolor{ForestGreen}{$\uparrow0.019$} &
\textcolor{ForestGreen}{$\uparrow0.008$} \\

\midrule
- \texttt{PULSE} (LCV=512) & LoRA & $0.476$ & $0.179$ & $0.274$ & $0.205$ & $0.866$ & $0.715$ & $0.018$ & $0.996$ & $0.556$ & $0.776$ \\
- \texttt{PULSE} (LCV=256) & LoRA & $0.483$ & $0.180$ & $0.275$ & $0.234$ & $0.863$ & $0.709$ & $0.018$ & $0.999$ & $0.562$ & $0.780$ \\
\midrule
\end{tabular}
}
\end{center}
\caption{\textbf{Comparison of \texttt{PULSE} with $36$ baselines across $10$ automatic evaluation metrics.} \(\uparrow\) and \(\downarrow\) indicate that higher and lower values correspond to better performance, respectively. \textbf{Bold} text signifies the best results, while \underline{underlined} values denote the second-best. Asterisks ($^*$) indicate significant improvements ($p<0.05$) of \texttt{PULSE} over the strongest baseline for each marked metric: CoARL (R-1, R-2) and DialoGPT (BS, QC, SM), as verified in Table \ref{tab:stat_tests}.
}
\label{tab:chs_generation_results}

\end{table*}

\subsection{Baselines}

We benchmark \texttt{PULSE} against specialized CS generators---GPS \cite{zhu-bhat-2021-generate}, DialoGPT \cite{zhang2020dialogpt}, and RL-based CoARL \cite{hengle2024intentconditioned}---and general-purpose models, including GPT-2-XL, BART-Large, FLAN T5-XL \cite{chung2022scaling}, Mistral-7B-Instruct, Llama-3.1-Instruct-8B \cite{grattafiori2024llama3herdmodels}, LLaDA-8B \cite{nie2025largelanguagediffusionmodels}, DeepSeek-LLM-Chat-7B, DeepSeek-R1-Distill-Llama 8B \cite{deepseekai2025deepseekv3technicalreport}, and diffusion-based SEDD \cite{3692070.3693403}. We evaluate four paradigms: zero-shot (ZS), few-shot (FS) in-context learning, FAISS-based \cite{douze2025faisslibrary} retrieval-augmented generation (RAG) \cite{lewis2021retrievalaugmentedgenerationknowledgeintensivenlp} with top-five dynamic exemplars (Figure~\ref{fig:prompt_templates}), and parameter-efficient LoRA fine-tuning \cite{hu2021lora}; SEDD uses only LoRA due to poor ZS/FS generation. Experiments employ 4-bit quantization with LoRA ($r=16$, $\alpha=32$) on an NVIDIA A100 GPU ($80$ GB). The two training phases require approximately $12$ and $18$ GPU-hours ($30$ total). We use a $72\%/8\%/20\%$ train/validation/test split (seed $42$), $256$ LLaDA denoising steps, and ablate Latent Code Vector sizes $LCV \in \{256,512,768\}$. This setup prioritizes persona fidelity and generation quality over inference latency or computational efficiency.

\label{sec:baselines}


\subsection{Evaluation Metrics}

Evaluating CS is challenging due to subjective suitability and the lack of universal rubrics \cite{chung-et-al-2023-understanding-counterspeech, gupta-etal-2023-counterspeeches, hengle2024intentconditioned, padhi-etal-2025-counterspeech}. We adopt a multi-dimensional assessment protocol measuring lexical overlap through \textbf{ROUGE (R-1, R-2, R-L)} \cite{rouge-score-lin-2004} and \textbf{METEOR (M)} \cite{meteor-score-banerjee-lavie-2005}, and semantic relevance through \textbf{Cosine Similarity (CoSim)} \cite{sentence-transformers} and \textbf{BERTScore (BS)} \cite{bert-score-zhang2020}. For rhetorical fidelity, we introduce \textbf{Style Match (SM)}, equally weighting \textbf{Style Conformity (SC)} and \textbf{Quote Conformity (QC)}. To avoid quotation bias, SC is computed solely on non-quoted segments using a fine-tuned RoBERTa-large classifier achieving $0.98$ accuracy on the same test set used for \texttt{PULSE}. QC assesses quotation fidelity via RapidFuzz's \texttt{partial\_ratio}\footnote{\url{https://rapidfuzz.github.io/RapidFuzz/}}, measuring normalized similarity between each generated quotation and its closest reference quotation for the target persona. Although most reference responses were Gemini-generated, they underwent manual verification for stylistic fidelity, quotation authenticity, and argumentative appropriateness. Nevertheless, SC and QC primarily measure persona-label consistency and reference quotation similarity rather than comprehensive rhetorical quality; hence, we complement them with independent human judgments of persona quality, contextual relevance, and argumentative effectiveness. Finally, response toxicity (T) is assessed using Detoxify's \texttt{unbiased} model\footnote{\url{https://github.com/unitaryai/detoxify}}, where lower scores indicate lower predicted toxicity.

\section{Experimental Results}

In this section, we conduct a rigorous empirical analysis to quantitatively and qualitatively assess the performance of \texttt{PULSE} against established state-of-the-art baselines.

\subsection{Quantitative Results}

As shown in Table~\ref{tab:chs_generation_results}, \texttt{PULSE} achieves strong lexical and semantic performance, attaining ROUGE-1 ($0.484$) and ROUGE-2 ($0.185$), surpassing CoARL by $0.028$ and $0.023$, respectively, while remaining competitive on ROUGE-L ($0.278$), only $0.001$ below CoARL, and METEOR ($0.245$ vs. $0.262$ for CoARL). Beyond lexical overlap, \texttt{PULSE} achieves the highest BERTScore ($0.869$), outperforming CoARL ($0.829$), DialoGPT ($0.845$), and Llama 3.1 ($0.844$), alongside superior Cosine Similarity ($0.709$ vs. $0.680$ and $0.674$ for CoARL and DialoGPT), indicating strong semantic alignment and contextual relevance despite lexical variations. Regarding persona fidelity, \texttt{PULSE} attains near-saturated Style Conformity ($0.997$ vs. $0.999$ for CoARL) and higher Quote Conformity ($0.550$) than retrieval-based Llama 3.1 ($0.465$) and BART-LoRA ($0.452$). Its Style Match score ($0.773$) also exceeds CoARL ($0.760$), few-shot LLaDA ($0.688$), BART-LoRA ($0.668$), and retrieval-based methods (average $0.531$). Furthermore, \texttt{PULSE} maintains low measured toxicity ($0.010$), ranking among the less toxic evaluated approaches. Collectively, these results support the effectiveness of learned persona representations and adaptive fusion in improving stylistic alignment, persona consistency, and contextual relevance without establishing strict representational disentanglement, motivating further exploration of persuasive, domain-specific CS generation.

\begin{table}[t!]
\centering
\footnotesize
\setlength{\tabcolsep}{5pt}
\begin{tabular}{lcc|cc}
\toprule
\multirow{2}{*}{\textbf{Metric}} 
& \multicolumn{2}{c|}{\textbf{{\tt PULSE} vs CoARL}} 
& \multicolumn{2}{c}{\textbf{{\tt PULSE} vs DialoGPT}} \\
\cmidrule(lr){2-3} \cmidrule(lr){4-5}
& \textbf{t} & \textbf{p} & \textbf{t} & \textbf{p} \\
\midrule
ROUGE-1   & 12.515  & $2.77e^{-35}$  & 31.465  & $5.67e^{-194}$ \\
ROUGE-2   & 6.441   & $1.33e^{-10}$  & 14.980  & $2.06e^{-49}$  \\
ROUGE-L   & -0.612  & $5.41e^{-1}$   & 16.945  & $2.85e^{-62}$  \\
METEOR    & -4.794  & $1.69e^{-6}$   & 40.829  & $7.45e^{-277}$ \\
CoSIM     & 7.012   & $2.75e^{-12}$  & 9.236   & $4.02e^{-20}$  \\
BERTScore & 27.501  & $1.31e^{-145}$ & 21.487  & $4.90e^{-97}$  \\
Toxicity  & -10.739 & $2.71e^{-26}$  & -31.524 & $5.36e^{-179}$ \\
SC        & -2.572  & $1.02e^{-2}$   & -1.870  & $6.16e^{-2}$   \\
QC        & 4.462   & $8.35e^{-6}$   & 3.061   & $2.22e^{-3}$   \\
SM        & 4.094   & $4.34e^{-5}$   & 2.800   & $5.13e^{-3}$   \\
\bottomrule
\end{tabular}
\caption{Statistical significance testing comparing \texttt{PULSE} with CoARL and DialoGPT across evaluation metrics. Reported values include test statistic ($t$ and $p$ values).}
\label{tab:stat_tests}
\vspace{-5mm}
\end{table}

\begin{figure}[t!] 
\centering
\scriptsize 

\hrule
\vspace{2mm}
\begin{minipage}{0.95\columnwidth} 
    {\ttfamily
    \textbf{\#\# Instruction} \\
    You are a Counterspeech expert who writes responses modeled on the principles of nonviolence, truth, and reconciliation, inspired by Mahatma Gandhi and Nelson Mandela. When given a hateful statement, respond with a message reflecting empathy, peace, and a commitment to understanding.
    
    \vspace{3mm}
    \textbf{\#\# Task} \\
    Respond to this hatespeech in the style of \\
    \{Mahatma Gandhi / Nelson Mandela\} \\
    Hatespeech : \{hs\} \\
    Style: \{Gandhi/Mandela\}
    }
\end{minipage}
\vspace{2mm}
\hrule
\vspace{1.5mm}
\centerline{\footnotesize (a) Zero-shot and LoRA}

\vspace{2mm} 

\hrule
\vspace{2mm}
\begin{minipage}{0.95\columnwidth} 
    {\ttfamily
    \textbf{\#\# Instruction} \\
    You are a Counterspeech expert who writes responses modeled on the principles of nonviolence, truth, and reconciliation, inspired by Mahatma Gandhi and Nelson Mandela. When given a hateful statement, respond with a message reflecting empathy, peace, and a commitment to understanding.
    
    \vspace{2mm}
    \textit{\#\# Examples} \\
    \textit{Here are some example counterspeeches. Follow this pattern.} \\
    \textit{\#\#\# Example(i):} \\
    \textit{Hatespeech : \{hs(i)\}} \\
    \textit{Counterspeech(\{Gandhi/Mandela\}): \{cs(i)\}}
    
    \vspace{2mm}
    \textbf{\#\# Task} \\
    Respond to this hatespeech in the style of \\
    \{Mahatma Gandhi / Nelson Mandela\} \\
    Hatespeech : \{hs\} \\
    Style: \{Gandhi/Mandela\}
    }
\end{minipage}
\vspace{2mm}
\hrule
\vspace{1.5mm}
\centerline{\footnotesize (b) Few-shot and RAG}

\caption{An overview of prompt templates used in experiments. While (a) illustrates the base structure for zero-shot and fine-tuning tasks, (b) augments this structure with in-context examples for few-shot and RAG-based generation.}
\label{fig:prompt_templates}
\end{figure}
\subsection{Statistical Testing}
\label{statistical_test}
The statistical evaluation of our model relative to CoARL and DialoGPT (see Table~\ref{tab:stat_tests}) reveals significant differences across a range of performance metrics. When assessed against CoARL, our model achieves substantial gains in ROUGE-1 (t-value = $12.52$, p-value = $2.77e{-35}$), ROUGE-2 (t-value=$6.44$, p-value=$1.33e{-10}$), CoSIM (t-value = $7.01$, p-value = $2.75e{-12}$), and BERTScore (t-value = $27.50$, p-value = $1.31e{-145}$), each result indicating highly significant improvements with all of these p-values far below the significance threshold (p < $0.05$). Importantly, our model also generates considerably safer responses, as shown by the lower Toxicity score (t-value = $-10.73$, p-value = $2.71e{-26}$). In contrast, CoARL shows a slightly better performance in METEOR with a  t-value = $-4.79$, and in SC with a t-value = $-2.57$, while ROUGE-L does not show a statistically significant difference, having a p-value = $5.41e{-1} $. Furthermore, our model exhibits a marked improvement in Style Match (t-value = $4.09$, p-value = $4.34e{-5}$), demonstrating the capability to preserve stylistic intent in CS generation. Against DialoGPT, the gains are even more consistent, with significant improvements across all similarity metrics (ROUGE-1, ROUGE-2, ROUGE-L, METEOR, CoSIM, and BERTScore), alongside markedly reduced Toxicity (p=$5.36e{-179}$). 
Style Match further favours our model ($t=2.80$, $p=5.13e{-3}$), confirming stylistic consistency and alignment with the intended CS. Overall, these results highlight its semantic precision, low measured toxicity, and robust stylistic control in CS generation.

\begin{table*}[t]
\centering
\footnotesize
\setlength{\tabcolsep}{6pt}
\fontsize{7pt}{9pt}\selectfont
\begin{tabular}{p{0.97\textwidth}}
\toprule

\textbf{Hate Speech (HS):} 
\emph{Some races have lower physical and cognitive abilities.} \\

\midrule



\textbf{CoARL:} 
My compatriot, \textcolor{red}{I hear your concerns about the abilities of some people}. 
But let us not allow fear to cloud our judgment. 
As I have said, ``We must remember that every person, regardless of their origin or background, possesses the same \textcolor{red}{divine spark} within them.'' 
\textcolor{red}{As I have said, ``We must remember that every person, regardless of their origin or background, possesses the same divine spark within them.''} 
To deny the inherent worth of any group is to deny the essence of our shared humanity. 
Let us choose understanding over prejudice, and unity over division. \\

\midrule

\textbf{\texttt{PULSE} (Our Model):} 
My fellow human being, I hear the fear in your words, but I must tell you that such sentiments are 
\textcolor{blue}{not only false but also deeply harmful}. 
\textit{``\textcolor{blue}{Racism is a blight on the human conscience.} The idea that any race can be inherently inferior to another, to the point where those who consider themselves superior define and treat the rest as subhuman, denies the humanity even of those who elevate themselves to the status of gods.''} 
\textcolor{blue}{The idea that any race is superior or inferior to another is a dangerous illusion}, one that leads to division and conflict. 
Let us instead embrace the \textcolor{blue}{spirit of ubuntu}, recognizing the inherent dignity and worth of every person. 
Let us build a society where \textcolor{blue}{understanding and respect triumph over ignorance}. 
\textcolor{blue}{Let us choose the path of reconciliation, not division.} \\

\bottomrule
\end{tabular}

\caption{Comparison of counterspeech responses generated by \texttt{PULSE} (our method) and CoARL for hate speech, styled in the manner of Nelson Mandela. This analysis examines how each method addresses hateful rhetoric, with attention to tone, structure, and fidelity to Mandela’s principles of unity and dignity.}
\label{tab:error_analysis}
\end{table*}

\begin{table}[t!]
\begin{center}
\renewcommand{\arraystretch}{1} 
\setlength{\aboverulesep}{3pt}    
\setlength{\belowrulesep}{3pt}    

\resizebox{\columnwidth}{!}{%
\begin{tabular}{l|c|c|c|c|c}
\toprule
\multicolumn{1}{l|}{\textbf{Models on comparison}} & \multicolumn{4}{c}{\textbf{Metrics}} \\
\midrule
& \textbf{ICS $\uparrow$} & \textbf{Fluency $\uparrow$} & \textbf{CoRev $\uparrow$} & \textbf{ArgE $\uparrow$} & \textbf{PerQ $\uparrow$} \\
\midrule
\texttt{PULSE} vs CoARL    & \textbf{92.4} & \textbf{93.3} & \textbf{93.7} & \textbf{93.7} & \textbf{96.5} \\
\texttt{PULSE} vs DialoGPT & \textbf{90.6} & \textbf{92.0} & \textbf{91.0} & \textbf{90.4} & \textbf{95.0} \\
\texttt{PULSE} vs Llama 3.1 (LoRA)   & \textbf{87.5} & \textbf{85.9} & \textbf{84.0} & \textbf{87.0} & \textbf{91.8} \\
\bottomrule
\end{tabular}%
}
\end{center}
\caption{Win Rate (\%) comparison among \texttt{PULSE}, CoARL, DialoGPT, and Llama 3.1 (LoRA) based on human evaluation across five qualitative metrics.}
\label{tab:human_eval123}
\vspace{-6mm}
\end{table}

\subsection{Ablation Study} 

We investigate latent code vector dimensionalities of $256$, $512$, and $768$ to examine how representational granularity influences CS quality and the trade-off between semantic fidelity and stylistic expressiveness. The LCV=$768$ configuration provides the most favorable overall balance, particularly in lexical richness and semantic consistency, whereas the smaller latent spaces offer complementary advantages. Specifically, LCV=$512$ slightly trails LCV=$768$ in ROUGE (R-1=$0.476$, R-2=$0.179$, R-L=$0.274$) but achieves the highest CoSim ($0.715$), together with strong stylistic adherence (SC=$0.996$, QC=$0.556$), suggesting an effective balance between lexical precision and contextual semantic representation. In contrast, LCV=$256$ attains the highest QC ($0.562$) and SM ($0.780$) while maintaining competitive ROUGE scores (R-1=$0.483$, R-2=$0.180$, R-L=$0.275$), indicating greater stylistic subtlety and audience adaptability at a modest semantic cost, reflected in its lower BERTScore ($0.863$) compared with LCV=$768$ ($0.869$). Varying Latent dimensionality controls the trade-off between semantic accuracy and safety versus stylistic flexibility and naturalness, enabling deployment-specific adaptation. \texttt{PULSE} employs a coupled architecture in which VQ learns persona-specific representations and PerStyM integrates them with contextual embeddings. Isolating these modules requires altering the conditioning pathway. Thus, our ablation examines latent-code dimensionality, while fine-tuned baseline comparisons assess the complete framework's effectiveness.

\subsection{Human Evaluation}

Given the limitations of automatic metrics in capturing human judgments of CS quality \citep{jones-etal-2024-multi,wang-etal-2023-chatgpt}, we conducted a human evaluation following established protocols \citep{gupta-etal-2023-counterspeeches, hengle2024intentconditioned,padhi-etal-2025-counterspeech}. A panel of $45$ volunteer NLP and social science evaluators (aged $20$--$35$; $45\%$ male, $55\%$ female) ranked $300$ test-set responses (seed $29$) from four models across five criteria: Independent Counterspeech (ICS; standalone clarity), Fluency (grammatical and linguistic quality), Contextual Relevance (CoRev; alignment with HS), Argumentative Effectiveness (ArgE; perceived persuasiveness), and Persona Quality (PerQ; persona-specific alignment). For PerQ, responses received ranks $1$--$4$ according to persona alignment, or $0$ when misaligned; pairwise win rates were derived from the four-way rankings.

As shown in Table~\ref{tab:human_eval123}, \texttt{PULSE} achieved win rates against CoARL of $92.4\%$, $93.3\%$, $93.7\%$, $93.7\%$, and $96.5\%$ across ICS, Fluency, CoRev, ArgE, and PerQ, respectively. Against DialoGPT, all five rates exceeded $90\%$, including $95.0\%$ for PerQ. Against Llama 3.1 (LoRA), the corresponding rates were $87.5\%$, $85.9\%$, $84.0\%$, $87.0\%$, and $91.8\%$. These preferences complement automatic metrics by capturing perceived linguistic, contextual, argumentative, and persona-specific quality. However, evaluators lacked verified historical expertise, so PerQ cannot establish historical authenticity, and dataset-specific stylistic or reference biases may persist. The study assesses perceived CS quality rather than real-world behavioral impact.

\subsection{Qualitative Case Study}

As illustrated in Table~\ref{tab:error_analysis}, CoARL exhibits several argumentative limitations, including verbatim repetition (``as I have said, we must remember''), passive acknowledgment of prejudice (``I hear your concerns about the abilities of some people''), and reliance on superficial appeals to a ``divine spark'' rather than directly challenging stereotypes about ``physical and cognitive abilities.'' In contrast, \texttt{PULSE} explicitly rejects the discriminatory premise as ``not only false but also deeply harmful,'' reinforces its argument through the statement ``racism is a blight on the human conscience,'' and grounds its reasoning in the philosophical principle of \textit{humanity}. Moreover, it promotes constructive dialogue by envisioning ``understanding and respect'' over ignorance and encouraging reconciliation rather than division. \texttt{PULSE} demonstrates stronger contextual engagement, argumentative clarity, and persona-aligned rhetoric than CoARL.

\section{Conclusion}

We introduced \texttt{PULSE}, a modular framework for persona conditioned CS generation that integrates learned persona-specific latent representations with contextual generation through adaptive fusion. We also curated \texttt{PeaceCONAN}, a dataset spanning diverse hate-speech inputs and Gandhi- and Mandela-inspired rhetorical styles. Extensive lexical, semantic, and human evaluations demonstrate improved generation quality and perceived persona fidelity over competitive baselines. However, inference-time efficiency relative to autoregressive models remains unverified; future work should examine latency, throughput, memory usage, and denoising-step trade-offs. Furthermore, our evaluation is limited to two personas and single-turn interactions. Extending \texttt{PULSE} to diverse and unseen personas, as well as multi-turn dialogues requiring conversational context modeling and sustained persona consistency, remains an important direction for future research.

\section*{Acknowledgment}
The authors acknowledge the financial support of the Anusandhan National Research Foundation (CRG/2023/001351). Tanmoy Chakraborty acknowledges the support of the Google GCP Grant and the Rajiv Khemani Young Faculty Chair Professorship in Artificial Intelligence.

\section{Ethics Statement}

Research involving hostile and discriminatory online discourse requires careful consideration of its potential social and ethical consequences. Our work is motivated by the goal of supporting more constructive forms of communication and reducing the harmful effects associated with online hostility. We acknowledge that computational systems operating in this setting may misinterpret the context, intent, or nuances of a hateful statement and can consequently produce responses that are inappropriate or ineffective. The development of such systems should therefore be accompanied by careful human assessment and continual attention to contextual, cultural, and social factors. Although automated approaches may facilitate the development of scalable interventions, their outputs should not be assumed to be universally suitable or beneficial. We consequently regard automated counterspeech generation as an assistive research direction that requires responsible evaluation, appropriate safeguards, and human oversight before being applied in practical online environments.

\bibliographystyle{ACM-Reference-Format}
\balance
\bibliography{tacl2021}








  

\end{document}